\documentclass[10pt,A4,conference]{IEEEtran}

\usepackage{geometry}
\usepackage{authblk}           
\usepackage[T1]{fontenc}
\usepackage{cite}
\usepackage{balance}
\usepackage[export]{adjustbox}
\usepackage[bookmarks=false]{hyperref}

\usepackage{url}           
\usepackage{hyperref} 

\ifCLASSOPTIONcompsoc
\usepackage[caption=false,font=normalsize,labelfont=sf,textfont=sf]{subfig}
\else
\usepackage[caption=false,font=footnotesize]{subfig}
\fi

\usepackage{algorithm}
\usepackage[noend]{algpseudocode}                       
\usepackage{amssymb}
\usepackage{amsthm}
\usepackage{array}
\usepackage{graphicx}
\usepackage[dvipsnames]{xcolor}
\usepackage{lettrine}

\usepackage[space]{grffile} 
\usepackage{etoolbox} 
\usepackage{url}
\usepackage{soul}

\usepackage{amsmath}

\definecolor{commblue}{RGB}{0,96,172}
\definecolor{groseille}{RGB}{181,31,31}

\usepackage{setspace}
\graphicspath{}

\begin{document}

\title{Lightweight Deep Learning-Based Multi-Class Physical-Layer Interference Detection in LoRaWAN }

\author[*]{Sainey Danso}
\author[*]{Amavi Dossa}
\author[*]{El Mehdi Amhoud}
\affil[$^*$]{College of Computing, Mohammed VI Polytechnic University (UM6P), Benguerir, Morocco} 
\affil[$^*$]{%
Emails: ({sainey.danso, amavi.dossa, elmehdi.amhoud})@um6p.ma
}

\maketitle
\begin{abstract}
The increasing heterogeneity of jamming and interference behaviors poses a growing challenge to the security of LoRaWAN networks. Most existing approaches treat jamming as a binary problem or rely on coarse network-layer indicators, limiting their ability to characterize diverse attack strategies. This paper proposes a lightweight DL-based multi-class physical-layer interference classification framework that operates directly on raw in-phase and quadrature samples. By learning waveform-level representations, the proposed model accurately distinguishes between packet collisions and several jamming types (constant, random, reactive, and deceptive jamming) within nominal LoRa packets under realistic channel conditions. The findings demonstrate that our proposed lightweight deep learning architecture achieves high classification accuracy while maintaining low latency and minimal resource usage. Its compact model size of 0.04\,MB makes it suitable for real-time deployment on embedded IoT devices. This work contributes to a practical solution for physical-layer interference awareness, with performance gains primarily driven by the proposed lightweight architecture.

\end{abstract}

\begin{IEEEkeywords}
     Collision, deep learning, interference detection, LoRa, LoRaWAN, machine learning, signal classification.
\end{IEEEkeywords}

\IEEEpeerreviewmaketitle

\section{Introduction}
The growing number of IoT devices has heightened concerns about interference sources such as packet collisions, and intentional jamming, leading to a decline in network capacity and reliability. Low-power wide-area networks (LPWANs) are wireless communication technologies designed to support long-range, low-power connectivity in the IoT ecosystem \cite{orlovs2025lpwan}.  Among LPWAN technologies, long-range wide-area network (LoRaWAN) has emerged as one of the most widely adopted solutions due to its cost effectiveness, energy efficiency, long communication range, minimal deployment costs, and open network architecture. These features have led to its extensive use in applications such as smart agriculture, industrial monitoring, and environmental sensing~\cite{bonilla2023systematic}.
However, LoRaWAN faces inherent challenges related to scalability and reliability, particularly in dense deployments. Its reliance on a pure ALOHA protocol at the medium access control layer increases collision probability and reduces throughput as the number of devices grows, while operation in unlicensed industrial, scientific, and medical (ISM) bands exposes transmissions to interference and external noise~\cite{hessel2023lorawan}. These limitations degrade communication reliability and quality of service, thereby increasing LoRaWAN’s vulnerability to diverse physical-layer interference conditions, including both unintentional collisions and intentional jamming, which can severely disrupt network operations.
\begin{figure}[t]
    \centering
    \includegraphics[width=0.9\linewidth]{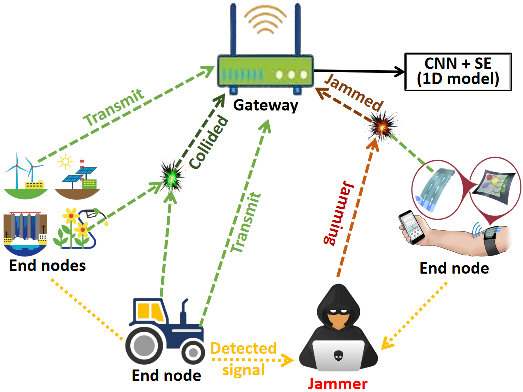}
    \caption{An illustrative system overview of a LoRaWAN network at the physical layer between End-nodes and a Gateway.}
    \label{fig:Network_setup}
    \vspace{-10pt}
\end{figure}

These threats compromise LoRaWAN systems, as they can silently disrupt communication, and many remain difficult to identify due to their low visibility and random nature. Most existing interference detection techniques in long-range (LoRa) predominantly rely on conventional packet-level metrics like metadata or other rule-based patterns such as packet delivery ratio (PDR), signal-to-noise ratio (SNR), and received signal strength indicator (RSSI)~\cite{kalokidou2022lorawan,ruotsalainen2022reactive}. While these methods can offer some indication of network anomalies, they often react too late, lack granularity, or fail to capture subtle physical-layer disruptions, especially in the presence of intelligent, intermittent, or low-power jammers.
\\
Machine learning (ML) techniques, particularly those based on in-phase and quadrature (IQ) samples analysis~\cite{robinson2023narrowband,sciancalepore2023jamming}, offer a promising avenue for proactive and fine-grained interference characterization. By leveraging the rich information contained in IQ data, ML models can learn complex patterns and anomalies at the physical layer that are not readily observable through traditional metrics. Fig.~\ref{fig:Network_setup} illustrates the LoRa system model considered in this work, showing the communication between end-nodes and the gateway.

To address this critical security challenge we design and implement a machine learning-based multi-class interference classification framework for LoRaWAN networks using direct analysis of raw IQ samples. The framework is developed to simulate, collect, and label IQ data under nominal, collided, and jammed conditions. Unlike prior work that primarily formulates interference detection as a binary problem, this work addresses the more challenging task of multi-class interference classification at the physical layer.

This work aims to enhance the resilience of LPWAN systems against diverse interference conditions and contribute to the development of intelligent, interference-aware IoT infrastructures. The proposed framework seeks to improve the accuracy, sensitivity, and responsiveness of physical-layer interference classification, thereby enhancing the reliability and adaptability of LoRa-based IoT systems. The key contributions of this paper are:

\begin{itemize}
    \item An in-depth analysis of LoRaWAN’s physical layer, highlighting vulnerabilities to collisions and jamming attacks and their impact on network performance.
    \item Design and implementation of practical collision and jamming scenarios in Matlab, generating nominal, jammed, and collided transmissions under controlled conditions.
    \item Development and evaluation of a lightweight deep learning model for multi-class classification of IQ samples, enabling fine-grained differentiation between interference types.
\end{itemize}
 The rest of the paper is structured as follows: Section II provides an overview of LoRaWAN and LoRa with security threats and vulnerabilities. Section III reviews related works on LoRaWAN jamming and collision detection. Section IV details our proposed architecture, Section V presents experimental results, while Section VI concludes the paper and suggests future work.

 \section{Overview of LoRa and LoRaWAN }
LoRa is a modulation technique based on chirp spread spectrum (CSS) for long-range, low-power communication. It operates at the physical layer of LoRaWAN which transmits data wirelessly, while LoRaWAN is a network protocol built on top of LoRa. LoRaWAN defines how IoT devices communicate and manage data in a network. LoRaWAN's architecture uses a star topology, and accommodates three different device types: (1) end device, (2) gateways, and (3) network server, which means that end devices (sensors and/or actuators) can communicate directly with one or more gateways. The gateways also forward uplink data from end devices (EDs) to the network server (NS) and transmit downlink messages from the NS back to the EDs. LoRaWAN defines three classes of EDs: Class A devices being the most power-efficient, waking only to transmit and briefly receive during two short windows before returning to sleep. Class B adds scheduled receive windows, while Class C stays in constant receive mode except during transmission. 

Class A is the default, but it has the highest and most variable latency. LoRa’s physical layer uses six spreading factors (SF) ranging from $\{7, 8, 9, 10, 11, 12\}$, configurable bandwidths (Bw): $\{125, 250, 500\}$~kHz and the general carrier frequency (CF) of $\{433, 868, 915\}$~MHz. These parameters define a trade-off between range, data rate, and power consumption. However, their predictable nature makes the physical layer susceptible to interference and jamming, which can significantly affect communication reliability in LoRa-based systems.

LoRaWAN implements security features such as AES-128 encryption and device authentication~\cite{ingham2020iot}, while its CSS modulation enhances robustness against noise and interference. Despite these protections, LoRaWAN remains exposed to various sources of interference and adversarial disruptions at the physical layer, including packet collisions, external interference, and intentional jamming attacks~\cite{adefemi2020survey,jouhari2023survey,ruotsalainen2022lorawan}. These challenges are further exacerbated by the open and unauthenticated nature of the LoRa physical layer. In particular, synchronized or aligned interference can significantly degrade performance by overwhelming gateway reception and preventing reliable packet decoding~\cite{hou2023jamming}. 

Moreover, since LoRa devices cannot verify transmitter authenticity, they are vulnerable to replay attacks, where captured join-requests or uplink frames are resent~\cite{mikhaylov2021uplink}, and collision attacks that increase airtime, energy consumption, and congestion~\cite{adelantado2017understanding}. Recent reports also show that unencrypted join-requests allow adversaries to sniff metadata and perform limited replay attempts in a military context capable of disrupting LoRaWAN communications~\cite{derache2024lorawan}. Moreover, interference may arise from in-band signals operating on the same frequency and spreading factor, or from high power out-of-band emissions exceeding spectral limits.

\begin{figure}[http]
    \centering  \includegraphics[width=0.9\linewidth]{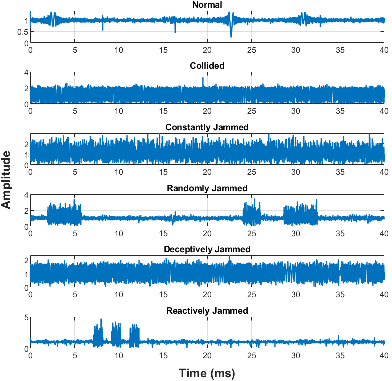}
    \caption{Hilbert Envelope of the Different LoRa signals in our database.}
    \label{fig:Spectrogram and Hilbert envelope}
    \vspace{-10pt}
\end{figure}

Furthermore, LoRaWAN’s low data rate and long transmission time make it particularly sensitive to interference, including low-power jamming and overlapping transmissions. Resource constraints at end devices further limit the ability to implement complex mitigation mechanisms, emphasizing the need for efficient and intelligent physical-layer analysis techniques. With end devices constrained by limited power and processing capability, adding stronger protections increases system complexity and reduces battery life. Fig.~\ref{fig:Spectrogram and Hilbert envelope} shows the Hilbert envelope under various interference conditions, highlighting distinct distortion patterns that motivate the development of a lightweight machine learning model for reliable interference detection.

\section{Related Works}
The widespread adoption of LoRaWAN across diverse IoT applications has intensified concerns about its vulnerability to interference and deliberate attacks. Since LoRaWAN operates in unlicensed ISM bands, it is naturally susceptible to both malicious and unintentional signal disruptions, including packet collisions and jamming attacks. While collisions are a natural consequence of the protocol’s pure ALOHA channel access, jamming represents an active threat that can lead to partial or complete denial of service (DoS). Jammers can operate in various modes, including constant, random, deceptive, and reactive, each producing distinctive interference patterns that affect network performance in different ways~\cite{ruotsalainen2022lorawan}.

Several studies have focused specifically on reactive jamming, which exploits flaws in CSS modulation, where the attacker monitors the channel and transmits high-power interference immediately after detecting a legitimate LoRa  preamble. Dossa et al.~\cite{dossa2025impact_pimrc} investigated reactive jamming attacks by emitting a controlled number of random symbols upon detecting LoRa transmissions, minimizing jammer exposure while effectively disrupting communication.
Perkovi\'{c} et al.~\cite{perkovic2021low} leveraged CAD-based triggering to induce collisions, while Sciancalepore et al.~\cite{sciancalepore2023jamming } proposed a stealthy low-airtime jamming approach for efficient disruption. Both constant and random jamming strategies have been investigated through simulations and experimental studies, consistently demonstrating sustained reductions in packet delivery ratio (PDR) and energy efficiency~\cite{ruotsalainen2022lorawan,kasturi2020detection}. Deceptive jamming, which involves transmitting fake LoRa-like preambles or packets, has received comparatively less attention; however, its capacity to circumvent basic energy-based detection methods makes it a notable threat~\cite{tan2020novel}.

In parallel, extensive research has examined LoRa packet collisions, which typically occur when two or more transmissions overlap in time and frequency while using the same spreading factor. Techniques such as FTrack and concurrent interference cancellation (CIC) leverage fine-grained timing and frequency offset estimation to recover colliding packets~\cite{shahid2021concurrent}. Unlike jamming, collisions often preserve the structural integrity of LoRa chirps, enabling partial or complete recovery under favorable conditions.

A variety of interference detection approaches for wireless networks have been explored in the literature using metadata and some PHY-layer approaches using ML/DL leveraging IQ samples to detect distinctive time–frequency signatures of each interference type~\cite{liu2023robust,sun2022robustness,alhazbi2023bloodhound}, for example, BloodHound+~\cite{sciancalepore2023jamming} performs early detection of jammers using spectrogram-based convolutional networks. Other works adopt lightweight, metadata-driven approaches, using abrupt changes in SNR, RSSI, and symbol timing to classify interference sources in real-time~\cite{kalokidou2022lorawan,saxena2022rss,kasturi2020detection}. Ruotsalainen et al.~\cite{ruotsalainen2022reactive} performed meta-data differencing based on RSSI, SNR and frame counter claiming a detection accuracy of up to 99\% can be achieved. Despite these advances, most existing works treat interference as either a binary detection problem or analyze collisions and jamming separately.

This work addresses this gap by formulating interference as a unified multi-class classification problem and proposing a lightweight IQ-based deep learning framework for LoRaWAN. The approach enables joint differentiation of nominal transmissions, packet collisions, and multiple jamming behaviors, providing a comprehensive view of physical-layer interference.
\vspace{-1pt}

\section{Methodology }
This section details the methodological framework used for detecting and classifying our signals through IQ signal analysis. Focused on strategic data collection from our setup, optimized IQ signal processing, and lightweight neural network implementation for resource constrained deployment, while building upon established research in LoRaWAN security, we employ quantitative experiments using Class A devices.

\subsection{Experimental Setup}
\begin{figure}[http]
    \centering
    \includegraphics[width=0.95\linewidth,height=0.32\linewidth]{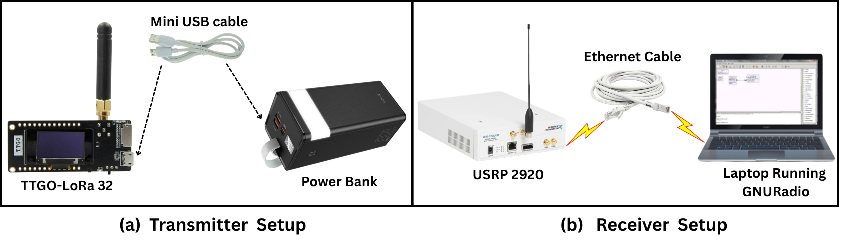}
    \caption{Components of the transmitter and receiver in our experimental setup.}
    \label{fig:Experimental-setup}
\end{figure}

We created an experimental testbed to collect our dataset under various controlled conditions with each session lasting 4--8 hours to capture channel variation. Fig.~\ref{fig:Experimental-setup} illustrates the experimental setup, including the transmitter, receiver, and supporting software used to generate and capture the dataset.
\subsubsection{Hardware used}
\begin{itemize}
    \item 
    TTGO-LoRa32, as transmitter
    \item
    USRP 2920 + Raspberry Pi 4, as receiver
    \item 
    Power bank, as energy source for the LoRa device
\end{itemize}

\subsubsection{Software used}
\begin{itemize}
    \item 
    GNU Radio, for simulation and system setup
    \item
    Python, for programming
    \item
    Matlab, for simulation, signal processing and analysis
\end{itemize}
The transmitter node was programmed to send configurable LoRa packets for our dataset generation, while the USRP-2920 connected to a laptop served as the receiver. This was conducted in a controlled hybrid environment combining indoor and outdoor conditions. The receiver was fixed on the third-floor balcony and in a lab with open windows, while the transmitter was manually relocated at varying distances and orientations to introduce spatial diversity.
 \vspace{5pt}

\subsection{ Dataset Construction}
To train our model, we built a dataset of raw IQ samples collected from multiple sources, spanning SF7–SF12 with a bandwidth of 125\,kHz. Nominal LoRa signals were captured using an SDR-based setup (GNU Radio) under realistic channel conditions, while additional samples were obtained from public repositories~\cite{tapparel} and controlled simulations in MATLAB to model diverse jamming behaviors.
The final dataset contains labeled IQ samples, balanced across six classes (nominal, collision, and four jamming types), with signal lengths ranging from 4096 to 100752 samples. This setup enables effective training while allowing fair comparison, and ensuring that performance gains are primarily attributable to the proposed architecture rather than dataset composition. 


 \vspace{5pt}

\subsection{ Our DL model architecture "Dinsa"}
\begin{figure}
    \centering
    \includegraphics[width=0.9\linewidth]{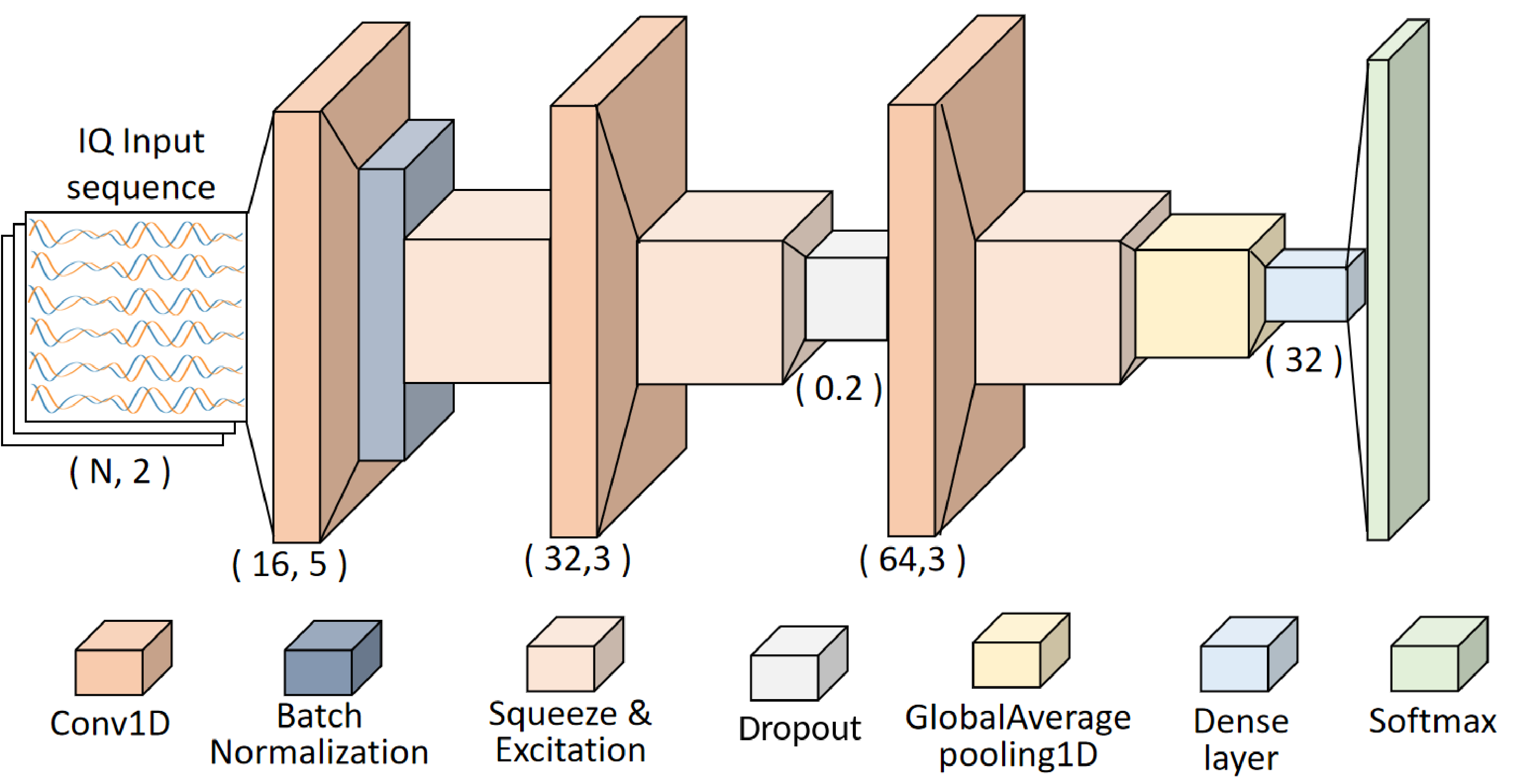}
    \caption{The proposed lightweight DL architecture.}
    \label{fig:DL_Architecture}
    \vspace{-10pt}
\end{figure}

Our neural network architecture is designed to operate directly on raw IQ samples of LoRa signals, leveraging the inherent structure in the IQ domain to learn and discriminate between nominal and interfered signals within our DL architecture, as shown in Fig.~\ref{fig:DL_Architecture}. Empirical evaluation showed that smaller input sizes reduce latency at the expense of accuracy, while very large inputs increase latency and computational load. To balance these trade-offs, we tested multiple architectures and selected the one that provides the best accuracy with low inference time and model size.

The proposed model "Dinsa" in Fig.~\ref{fig:DL_Architecture}, takes in complex IQ sequences of variable length, leveraging a progressive feature-extraction hierarchy with increasing channel depth (Conv1D 16→32→64) and stride-based temporal downsampling. Each convolution block is enhanced with a squeeze–excitation (SE) attention module, enabling adaptive channel re-weighting and improved discrimination of subtle jamming signatures. A global average pooling layer is introduced to produce a fixed-length embedding for classification through a small dense head, while L2 regularization and dropout provide robustness against overfitting by randomly deactivating neurons during training. Finally, to give the output of a given signal, the softmax layer maps the class probability of the given classes.
\vspace{10pt}
\section{Experimental Results}
We evaluate performance in terms of receiver operating characteristics (ROC), F1-score, sensitivity, latency and model size. We subsequently present a comparative analysis with baseline models to highlight the lightweight yet effective nature of our architecture.\\
\vspace{-10pt}

\subsection{ Model Training}
\begin{figure}
    \centering    \includegraphics[width=1.0\linewidth,height=0.48\linewidth]{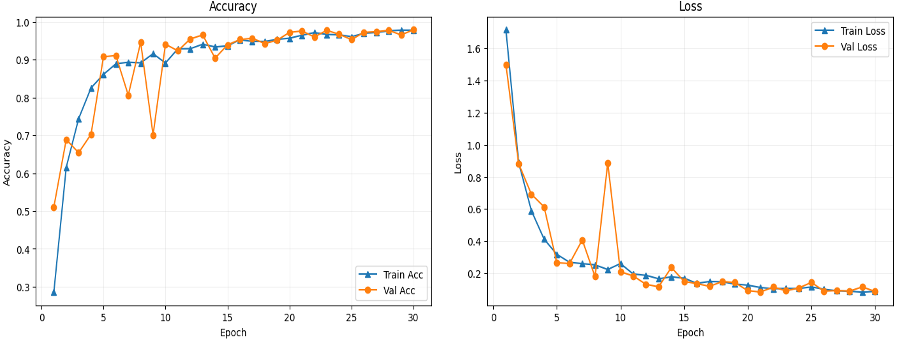}
    \caption{The graph of accuracy and loss during training.}  
    \label{fig:Training_graphs}
 \vspace{-10pt}
\end{figure}

The model is trained within a GPU environment and class balancing was ensured during training using stratified sampling. The processed dataset is divided into training, validation, and test sets using an 80/10/10 split. We then built variable-length TensorFlow datasets with per-sample normalization and trained our Dinsa model, using Adam optimization with a learning rate of 0.001, trained over 30 epochs, while using ROC as the evaluation metric. Backpropagation is used to minimize categorical cross-entropy loss and improve accuracy. Model quantization using INT16 precision is subsequently applied to reduce model size and inference latency without significantly degrading accuracy. Fig.~\ref{fig:Training_graphs} illustrates the effectiveness of our architecture, as shown during training, both accuracy and loss showed stable convergence across 30 epochs, while validation curves indicated strong predictive performance on new data, which achieved $97.39\%$ training accuracy and $97.90\%$ validation accuracy.

\begin{figure}[ht]
    \centering   \includegraphics[width=0.9\linewidth]{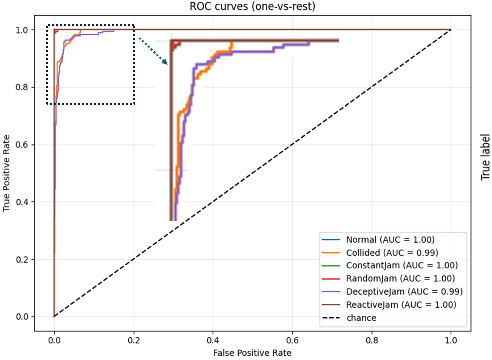}
    \caption{ROC curves showing the TP versus FP rates across thresholds.}
    \label{fig:ROC_matrix}
\end{figure}

\begin{table}[ht]
\centering
\caption{Summary of Model Performance and Specifications}
\begin{tabular}{lll}
\hline
\textbf{Category} & \textbf{Metric} & \textbf{Result} \\
\hline
\textbf{Training} & Training Accuracy & 97.39\% \\
                  & Validation Accuracy & 97.90\% \\
\textbf{Testing}  & Test Accuracy & 96.00\% \\
                  & Test Loss & 0.0866 \\
\textbf{Classification} & Precision (avg) & 0.96 \\
                         & Recall (avg) & 0.96 \\
                         & F1-Score (avg) & 0.96 \\
                         & AUC (approx.) & 0.95--0.99 \\
\textbf{Efficiency} & Inference Latency & 0.872 ms \\
                  
\textbf{Model Specs} & Total Parameters & 11764 \\
                     & Model Size & 0.04 MB \\
\hline
\end{tabular}
\label{tab:model_summary}
\vspace{-5pt}
\end{table}

Table~\ref{tab:model_summary} summarizes the effectiveness of our proposed architecture, which attains high classification accuracy and strong generalization performance while maintaining low computational cost, low latency, and a small number of trainable parameters.

\subsection{ Performance Evaluation}
Fig.~\ref{fig:ROC_matrix} illustrates the performance of our model, which was trained on valid IQ samples. The model achieved a test accuracy of 96.0\% with an average precision, recall, and F1-score of 0.96 across all six classes, demonstrating reliable multi-class jamming detection. ROC analysis further confirmed our model’s discriminative ability as accuracy alone can be misleading for imbalanced datasets, with our area under the ROC curve (AUC) values near-perfect class wise predictions, reflecting excellent true positive rates (TPR), low false positive rates (FPR), and strong overall discriminative performance.

To ensure a more balanced evaluation, performance metrics are employed: TP = True Positives, FP = False Positives, TN = True Negatives, and FN = False Negatives.

\begin{equation}
\scalebox{1.2}{$
\text{Precision} = \frac{TP}{TP + FP}
$}
\end{equation}

\begin{equation}
\scalebox{1.2}{$
\text{Recall (TPR)} = \frac{TP}{TP + FN}
$}
\end{equation}

\begin{equation}
\scalebox{1.2}{$
\text{F1-Score} = 2 \cdot \frac{\text{Precision} \cdot \text{Recall}}{\text{Precision} + \text{Recall}}
$}
\end{equation}

\begin{table}[t]
\centering
\caption{Per-Class and Global Accuracy of our Dinsa Model}
\begin{tabular}{lll}
\hline
\textbf{Category} & \textbf{Metric} & \textbf{Result} \\
\hline
\textbf{Class Accuracy} & Random Jamming & 100\% \\
                        & Constant Jamming & 100\% \\
                        & Reactive Jamming & 98\% \\
                        & Deceptive Jamming & 88\% \\
                        & Collided Signals & 92\% \\
                        & Normal Signals & 100\% \\
\textbf{Overall}        & Global Accuracy & 96\% \\
\hline
\end{tabular}
\label{tab:Dinsa_accuracy}
\vspace{-5pt}
\end{table}
As illustrated in Table ~\ref{tab:Dinsa_accuracy}, our model performs exceptionally well, achieving outstanding accuracy in several classes and maintaining a strong overall accuracy of 96\% across all six categories.
\vspace{5pt}

\subsection{Performance comparison with recent ML and DL models}
We evaluated our proposed model Dinsa against recent machine learning and deep learning architectures. Table~\ref{tab:model_compare} presents a quantitative comparison with existing jamming detection models in terms of input type, accuracy (Acc.), latency, and model size. This includes image-based detectors such as BloodHound+~\cite{sciancalepore2023jamming}, which process 2D I-Q density histograms (Histo.) as input, Narrowband Interference (NBI) using deep two-dimensional convolutional neural networks (2D-CNNs)~\cite{robinson2023narrowband}, and metadata differencing (Metadata Diff.) approaches based on RSSI, SNR, or delay variations~\cite{ruotsalainen2022reactive}. While these models achieve high accuracy, they often require complex preprocessing, feature engineering, or high computational cost. In contrast, our model operates directly on raw IQ samples with low latency and minimal resource requirements, capable of supporting real-time operation on resource-constrained hardware.

\begin{table}[H]
\centering
\caption{Comparison of Jamming Detection Models}
\begin{tabular}{lccccc}
\hline
\textbf{Model} & \textbf{Input} & \textbf{Acc.} & \textbf{Latency} & \textbf{Size} \\
\hline
BloodHound+ 
& Histo.
& $>99\%$ 
& $\sim500$ ms 
& 44 MB \\
NBI-CNN 
&  IQ 
& $92$--$99\%$ 
& $<10$ ms 
& 5 MB \\
Metadata Diff. 
& RSSI
& $\sim99\%$ 
& $\sim0.1$ ms 
& 0.1 MB \\
\textbf{Ours (Dinsa)} 
&  IQ 
& 95-99\%
& 0.87 ms
& \textbf{0.04 MB} \\
\hline
\end{tabular}
\label{tab:model_compare}

\end{table}

\subsection{Discussion}

The results demonstrate that raw IQ samples contain sufficient discriminative information to distinguish between nominal transmissions, collisions, and diverse jamming strategies at the physical layer. The model implicitly learns features such as temporal energy variations, chirp distortions, and frequency inconsistencies induced by different interference sources.
The high classification accuracy for constant and random jamming suggests that sustained or irregular interference introduces pronounced waveform distortions that are easily separable in the IQ domain. In contrast, the relatively lower accuracy for deceptive jamming and collisions highlights their structural similarity to legitimate LoRa chirps, requiring finer discrimination of subtle signal perturbations.

From a system perspective, the proposed model achieves only 0.04\,MB model size and sub-millisecond latency, which can be integrated at the LoRaWAN gateway to classify interference in real time. This enables adaptive responses such as channel switching, adaptive data rate adjustment, or interference-aware scheduling, supporting more resilient and self-optimizing networks.
\vspace{1pt}

\section{Conclusion}
This work presents Dinsa, a lightweight model for real-time LoRaWAN multi-class interference classification using raw IQ samples. It achieved 95-99\% accuracy across five interference scenarios, with high F1-scores, and AUC values approaching unity. The model has a footprint of only 11764 parameters, and a compact model size, which enables sub-millisecond inference, and reduced memory requirements, making it suitable for deployment on low power LoRaWAN gateways. By avoiding spectrograms and feature engineering, Dinsa exhibits measurable gains in computational efficiency over 2D-CNN and image-based detectors while offering an alternative to metadata-dependent approaches under the evaluated experimental conditions. Moreover, the results confirm that our compact IQ-based architectures offer an effective solution for physical-layer security in LPWAN systems.

Despite its strong performance, Dinsa has limitations. The dataset is offline and does not capture adaptive or evolving jammer strategies, which may limit generalization in dynamic environments. Furthermore, the current evaluation also focuses on a single gateway, without leveraging spatial diversity.

Future work includes integrating online/continual learning for evolving jammers, multi-gateway collaboration for improved localization and resilience, and jamming cancellation/mitigation to restore link quality.

\end{document}